\documentclass{optica-article}
\journal{opticajournal}
\articletype{Research Article}
\usepackage{amsmath,booktabs,placeins}
\usepackage{pifont}
\providecommand{\checkmark}{\mbox{\ding{51}}}
\hypersetup{
  pdftitle={RVWNet: Range-View Wavelet Networks for LiDAR Semantic Segmentation},
  pdfauthor={Guoping Wang, Chuang Chen, Yang Wang, Yi Lin, Wenyi Ge},
  pdfkeywords={LiDAR point clouds, semantic segmentation, Haar wavelets, occupancy awareness, anisotropic context}
}

\begin{document}
\title{RVWNet: Range-View Wavelet Networks for LiDAR Semantic Segmentation}
{\hypersetup{urlcolor=authorcolor}\author{Guoping Wang,\authormark{1} \href{https://orcid.org/0009-0008-0689-3985}{Chuang Chen},\authormark{2} Yang Wang,\authormark{1}\\\href{https://orcid.org/0000-0002-7194-5023}{Yi Lin},\authormark{2} and \href{https://orcid.org/0009-0006-2731-6074}{Wenyi Ge}\authormark{1,*}}}
\address{\authormark{1}Chengdu University of Information Technology, Chengdu 610225, China\\
\authormark{2}National Key Laboratory of Fundamental Science on Synthetic Vision, College of Computer Science, Sichuan University, Chengdu 610065, China}
\email{\authormark{*}\href{mailto:gewenyi15@cuit.edu.cn}{gewenyi15@cuit.edu.cn}}

\begin{abstract*}
In recent years, LiDAR semantic segmentation has become a key technology for three-dimensional scene understanding in advanced autonomous driving systems and mobile robots.
  Projecting unordered three-dimensional point clouds into regular two-dimensional range images has provided an effective way to process large-scale point clouds using two-dimensional networks efficiently.
  However, range images inherently exhibit uneven observation coverage and different axial topologies. Uniform feature processing struggles to exploit local observations fully and introduces inappropriate spatial associations during multiscale context aggregation.
  We therefore propose RVWNet, a semantic segmentation framework designed to fully exploit range-image observations and spatial structure. First, explicit occupancy encoding represents the observation validity of individual range-image cells and provides observation-support constraints for feature propagation. Second, a mask-aware wavelet refinement mechanism adaptively regulates wavelet-subband updates according to the local proportion of valid observations and constrains residual injection locations, improving the reliability of local feature updates. Finally, an anisotropic wavelet context module aligns multiscale context aggregation with scanning topology to enhance cross-scale feature interactions. RVWNet achieves mIoU scores of 70.4\% and 78.3\% on the SemanticKITTI and nuScenes validation sets, respectively, demonstrating competitive performance and outperforming existing state-of-the-art methods.
\end{abstract*}

\smallskip
\noindent{\footnotesize\textbf{\textsf{Keywords:}} LiDAR point clouds, semantic segmentation, Haar wavelets, occupancy awareness, anisotropic context\par}

\section{Introduction}\label{sec:p4}

LiDAR has been widely used in autonomous driving and mobile robotics owing to its high-precision three-dimensional perception capabilities~\cite{guo2021deep}. By assigning a semantic label to each point, point cloud semantic segmentation provides important semantic information for environmental perception and subsequent intelligent decision-making. However, the unordered nature, nonuniform distribution, and spatial sparsity of LiDAR point clouds limit feature representation and consequently affect accurate semantic classification~\cite{guo2021deep,zhang2020polarnet}. Effectively exploiting geometric and semantic information in point clouds to improve segmentation accuracy in complex scenes therefore remains a key challenge~\cite{zeng2024large,song2026urban}.

Existing LiDAR point cloud semantic segmentation methods primarily differ in their point cloud representations and feature modeling strategies. Point-based methods extract local geometric features by directly modeling spatial relationships among points~\cite{qi2017pointnet,hu2020randla}, whereas voxel-based methods construct structured feature representations through spatial discretization and sparse convolution~\cite{choy2019spatio,zhu2021cylindrical}. However, these two classes of methods typically rely on neighborhood searches or 3D spatial partitioning, which incur substantial computational overhead, while voxel discretization may also lead to the loss of local geometric details. Furthermore, some studies seek to further exploit the complementary strengths of features from multiple sources by fusing LiDAR and image information~\cite{zhao2024lif,leng2026kd} or jointly utilizing different representations, such as points, voxels, and projections~\cite{liong2020amvnet,xu2021rpvnet}. However, spatial misalignment between different modalities or representations may introduce errors in feature association, thereby affecting the accuracy of semantic information fusion.

\begin{figure}[!htbp]
\centering
\includegraphics[width=\linewidth]{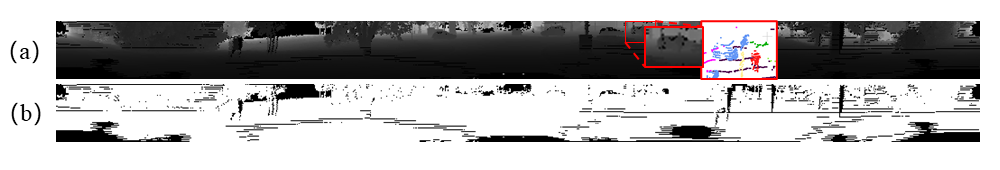}

\caption{(a) A two-dimensional range image illustrating irregular local spatial structures, and (b) its corresponding binary occupancy map showing the spatial nonuniformity of valid observations.}\label{fig:1}
\end{figure}

In recent years, projecting three-dimensional LiDAR point clouds into two-dimensional images has facilitated semantic feature extraction with established two-dimensional networks by converting unordered point clouds into regular grids~\cite{wu2018squeezeseg,milioto2019rangenet}. Compared with direct feature modeling in 3D space, this representation offers the advantages of a regular structure and high computational efficiency. However, as shown in Fig.~\ref{fig:1}, projecting 3D point clouds onto 2D range images does not eliminate the irregularities in the distribution of observations and the spatial structure of the original point clouds. Instead, these irregularities manifest themselves in different forms in the 2D feature representation, posing challenges to local feature updates and multiscale context modeling. Specifically, the two main challenges are as follows.

First, the geometric characteristics of LiDAR scanning and differences in scene visibility result in nonuniform observation coverage across the projection grid, forming a spatial structure in which valid observations and empty cells are interspersed. This makes it difficult to distinguish unobserved regions from weak feature responses in regions with valid observations, thereby causing features that lack support from actual observations to participate in local information aggregation and updates, reducing the reliability of feature representations.

Second, the two axes of a range image correspond to different scanning scales. As features are progressively downsampled, a uniform context expansion strategy may result in insufficient structural associations along one axis and premature aggregation of information over a large spatial extent along the other, thereby affecting the complete representation of object structures and the accurate discrimination of class boundaries.

To address the above problems, we propose RVWNet, a semantic segmentation network based on range image. To fully exploit the multiscale structures and directional details in range images, the network introduces two-dimensional Haar wavelets to decompose range features into low-frequency structural components and directional high-frequency detail components, providing a unified subband representation for local feature refinement and deep context modeling. Unlike approaches that directly use wavelets as a general-purpose feature transform, RVWNet further incorporates the observation states and scanning structure of range images into the wavelet feature modeling process to enhance the ability of wavelet features to represent scene geometry and semantic boundaries.

Specifically, we first construct range image features based on the projection locations of points in the point cloud and simultaneously generate a binary occupancy map, providing observation-state constraints for subsequent feature updates. We then introduce a mask-aware wavelet refinement (MAWR) mechanism that uses local observation support to regulate wavelet subband updates and adds the resulting residual to the range features at occupied cells. This reduces the interference of empty cells with local structural modeling and improves the reliability of feature updates in sparsely projected regions. Finally, as features are progressively downsampled, the network introduces an anisotropic wavelet context (AWC) module, which adjusts the extent of context expansion according to feature scale and scanning direction, enabling multiscale feature aggregation to adapt to the axial structure and boundary relationships of range images, thereby enhancing the network's ability to represent object structures and class boundaries. Through these designs, RVWNet exploits structural and detail information in range images to learn more discriminative semantic features and improve segmentation accuracy.

Our main contributions are summarized as follows:

\begin{enumerate}

\item We propose RVWNet for LiDAR range-view semantic segmentation. It integrates observation support constraints and scan structure adaptation into wavelet feature modeling to better capture local structures and multiscale semantic relationships.

\item We propose the MAWR mechanism to regulate wavelet subband updates according to local occupancy and restrict residual injection to occupied cells, thereby reducing interference from responses that lack observation support.

\item We propose the AWC module that adapts context aggregation along each axis to feature scale and scan topology. It enhances cross-scale structural associations and provides contextual cues for object structure representation and class boundary discrimination.

\item We conduct benchmark experiments on the SemanticKITTI and nuScenes validation sets. RVWNet achieves mIoU scores of 70.4\% and 78.3\%, respectively, demonstrating that our network framework achieves higher accuracy.

\end{enumerate}

\FloatBarrier
\section{Related work}\label{sec:p18}

\subsection{Methods based on 3D spatial representations}\label{sec:p19}

Existing methods for 3D point cloud semantic segmentation primarily organize spatial information using point-based, voxel-based, or collaborative representations~\cite{park2023pcscnet}. Point-based methods learn features directly from the original point set. PointNet~\cite{qi2017pointnet} uses symmetric functions to establish a permutation-invariant representation of the point set, while PointNet++~\cite{qi2017pointnetb} further introduces hierarchical sampling and local neighborhood aggregation to extract geometric structures at different scales. KPConv~\cite{thomas2019kpconv} defines point cloud convolutions using learnable kernel points, whereas RandLA-Net~\cite{hu2020randla} reduces the computational cost of processing large-scale point clouds through random sampling and local feature aggregation. More recently, Point Transformer V3~\cite{wu2024point} has enhanced long-range feature interactions in large-scale point clouds through serialized point cloud organization and attention mechanisms. These methods can preserve point-level geometric details relatively well, but typically rely on neighborhood searches or the construction of local relationships, resulting in high computational complexity.

Voxel-based methods partition 3D space into regular grids and use sparse convolutions to extract features from non-empty voxels. Cylinder3D~\cite{zhu2021cylindrical} adopts a cylindrical partition based on the spatial distribution of LiDAR scenes to reduce the occupation of uninformative space and improve feature modeling in distant regions. SVASeg~\cite{zhao2022svaseg} introduces attention into sparse voxel representations to strengthen feature interactions among different spatial locations. Voxel representations facilitate the use of local connectivity and hierarchical structures in convolutional networks. However, voxel resolution directly affects computational cost and the ability to preserve geometric details, while quantization errors may still lead to the loss of information about small objects and class boundaries.

SPVNAS~\cite{tang2020searching} jointly uses point and voxel features for sparse feature learning. Some studies further incorporate image, bird's-eye-view, or range-image information and enhance semantic discrimination through cross-representation feature fusion~\cite{xu2021rpvnet,liong2020amvnet,zhao2024lif}. Multi-representation fusion enriches geometric and semantic information, but the differing resolutions and neighborhood organizations of these representations mean that a trade-off between detail preservation and computational efficiency remains necessary. We therefore use a regular 2D representation for feature computation and apply wavelet decomposition and reconstruction to extract structural and detail information, aiming to balance feature representation capability with computational efficiency.
\subsection{Methods based on projection representations}\label{sec:p21}

Projection-based methods map 3D point clouds onto a regular 2D plane according to LiDAR scanning geometry, then use 2D convolutional networks for feature extraction and semantic prediction~\cite{he2025radial}. SqueezeSeg~\cite{wu2018squeezeseg} combines spherical projection with a lightweight 2D network to enable fast point cloud segmentation for road scenes. RangeNet++~\cite{milioto2019rangenet} uses a range-image encoder for 2D semantic prediction and maps the results back to the point cloud. SalsaNext~\cite{cortinhal2020salsanext} enhances local structural representation and boundary prediction in range images through residual structures, dilated convolutions, and context aggregation. With the development of 2D vision networks, methods such as RangeViT~\cite{ando2023rangevit} introduce vision Transformers into range-image feature modeling to expand the contextual scope of 2D representations. Methods such as FRNet~\cite{xu2025frnet} organize 3D point clouds and 2D projections through frustum or range features to facilitate information exchange between them, while FARVNet~\cite{chen2025farvnet} further designs a fast segmentation architecture around range views to improve inference efficiency in complex scenes. These methods enhance context modeling in projection-based representations. However, when features are aggregated over a large spatial extent, local structural differences are often weakened, resulting in blurred object boundaries and reduced segmentation accuracy. In this study, we preserve local details by refining and enhancing local structural information, and adjust the extent of context aggregation according to scanning direction and feature scale to learn more discriminative semantic features.

\subsection{Wavelet-based feature modeling}\label{sec:p23}

Wavelet transforms decompose an input signal into low-frequency approximation components and high-frequency detail components using scale- and direction-dependent basis functions, and recover its spatial-domain representation through the inverse transform. Compared with multiscale modeling that relies solely on pooling or stacked convolutions, wavelet decomposition can preserve the locations and directions of local variations while reducing spatial resolution. Wavelet CNN~\cite{fujieda2018wavelet} introduces the discrete wavelet transform into convolutional networks to construct an architecture with multiscale feature representation capability. MWCNN~\cite{liu2018multi} further combines multilevel wavelet decomposition with convolution operations. For image restoration, it uses low-frequency components to expand the context range and high-frequency components to preserve texture and edge details. Existing studies show that wavelet subbands can provide relatively distinct representations of structural and detail information. However, most methods assume that the input data have relatively complete and uniform spatial support, an assumption that limits their applicability to LiDAR range images affected by sparse scanning and occlusion. Building on these studies, we model wavelet features in conjunction with observation support and scanning geometry to improve the alignment between frequency representations and LiDAR scanning geometry.

\FloatBarrier
\section{Method}\label{sec:p25}

\begin{figure}[!htbp]
\centering
\includegraphics[width=\linewidth]{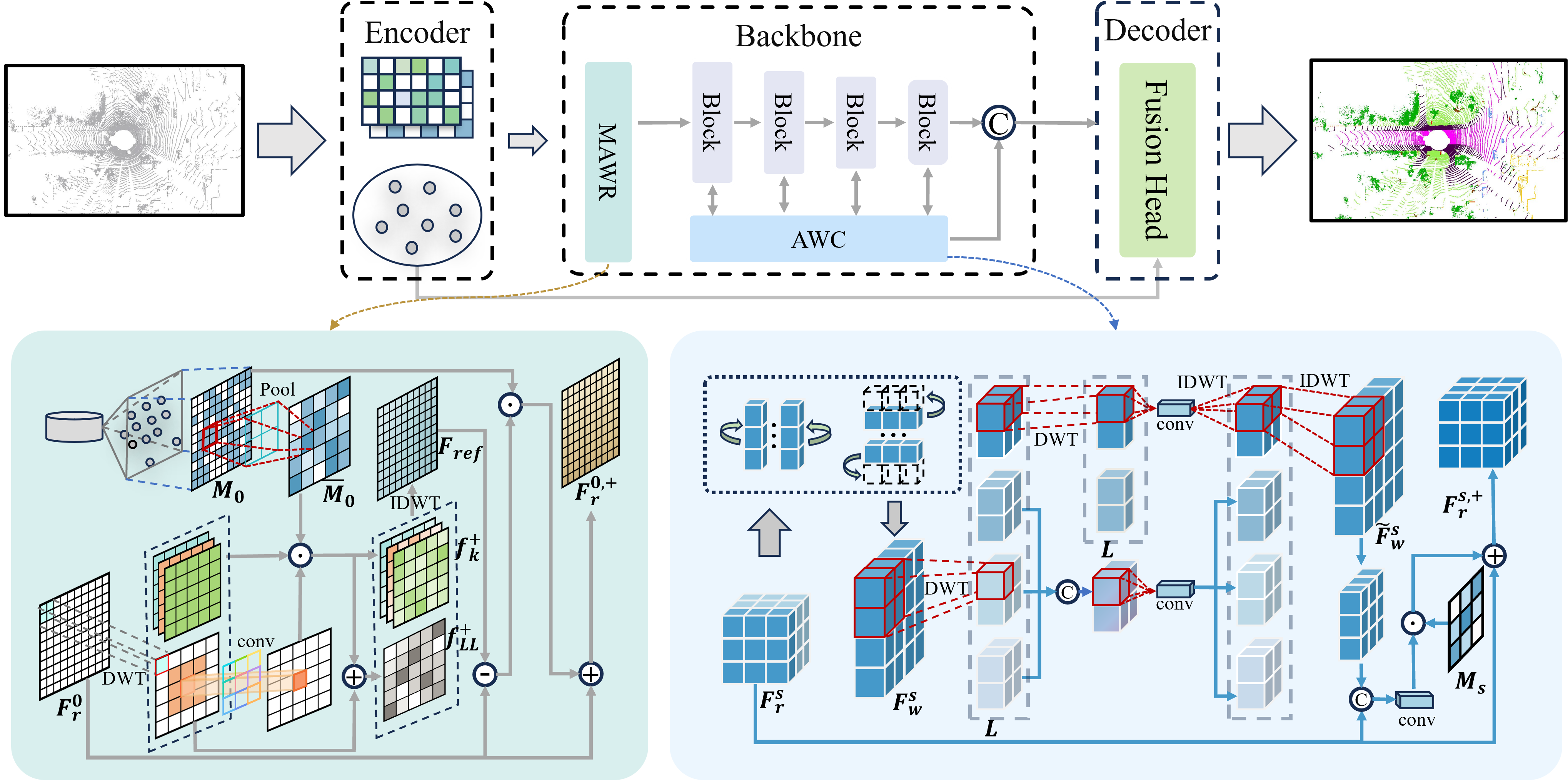}

\caption{Overall architecture of RVWNet. (1) The encoder generates point-level and range features. (2) The backbone uses MAWR for occupancy-constrained local refinement of the initial range features, after which the corresponding AWC module enhances each stage with multiscale directional context. (3) The fusion head integrates multilevel range features from the backbone with point-level features to produce point-wise semantic predictions.}\label{fig:2}
\end{figure}

In this section, we first describe the role of Haar wavelets in range-feature modeling and clarify how low-frequency structural components and directional high-frequency components provide the representational basis for subsequent occupancy-constrained and directional context modeling. We then explain the mask-aware wavelet refinement mechanism (MAWR) and the anisotropic wavelet context (AWC) module, based on the construction of point cloud projection occupancy encoding. Finally, we describe the optimization objective and loss functions. The overall workflow of the proposed RVWNet framework is shown in Fig.~\ref{fig:2}.

\subsection{Haar wavelet transform}\label{sec:p29}

After 3D point clouds are projected into 2D range images, range features are represented on regular grids that are convenient for computation. However, local structures and directions of variation differ across locations. If uniform local operations are applied only in the original space, structural responses and detail responses are difficult to distinguish explicitly. Therefore, we introduce two-dimensional Haar wavelets as an analysis and reconstruction tool for range features, using their explicit subband structure and multiscale decomposition capability to provide a unified feature representation space for the entire RVWNet framework.

\begin{figure}[!htbp]
\centering
\includegraphics[width=\linewidth]{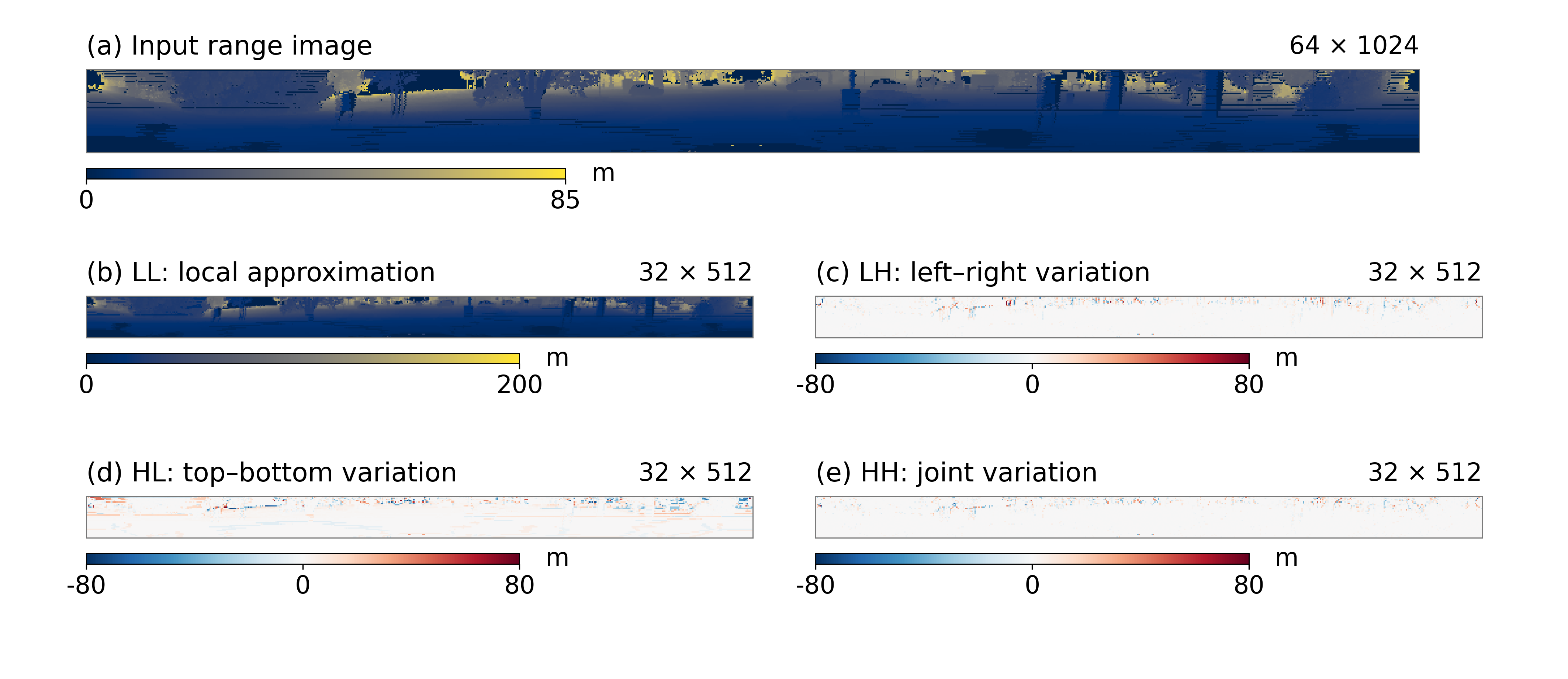}

\caption{A LiDAR range image and its two-dimensional Haar wavelet decomposition. (a) The input range image. (b) The low-frequency approximation subband LL, which preserves the overall structure of the scene. (c) and (d) The detail subbands LH and HL, which capture local variations along the horizontal and vertical directions, respectively. (e) The detail subband HH, which captures joint variations along both directions. After decomposition, the spatial resolution of each subband is reduced from $64 \times 1024$ to $32 \times 512$.}\label{fig:3}
\end{figure}

As shown in Fig.~\ref{fig:3}, given the input range features \(\mathbf{F}_{r} \in \mathbb{R}^{B \times C \times H \times W}\), an input projection first maps the channel dimension to \(C_{w}\), yielding \(\mathbf{F}_{w} = \Phi_{\text{in}}(\mathbf{F}_{\mathbf{r}}) \in \mathbb{R}^{B \times C_{w} \times H \times W}\). Orthogonal Haar decomposition is applied to each 2 by 2 local block of \(\mathbf{F}_{w}\) to obtain a low-frequency approximation subband and three directional high-frequency detail subbands:

\begin{equation}
\left( f_{\text{LL}},f_{\text{LH}},f_{\text{HL}},f_{\text{HH}} \right) = \mathcal{D}\left( F_{w} \right),
\label{eq:p34m0}
\end{equation}

\noindent where \(\mathcal{D}\left( \cdot \right)\) denotes two-dimensional Haar wavelet decomposition. The low-frequency approximation subband \(f_{\text{LL}}\) represents local average responses and smooth structures; \(f_{\text{LH}}\) and \(f_{\text{HL}}\) represent local variations along the horizontal and vertical directions, respectively, and \(f_{\text{HH}}\) represents joint high-frequency variations along both directions. The corresponding inverse Haar transform is denoted by \(\mathcal{D}^{- 1}\left( \cdot \right)\).

\FloatBarrier
\subsection{Occupancy-aware encoding}\label{sec:p36}

Let the input point cloud be \(\mathcal{P} = \{\mathbf{p}_{i}\}_{i = 1}^{N}\), where \(\mathbf{p}_{i} = \left( x_{i},y_{i},z_{i},a_{i} \right)\). The coordinates \((x_{i},y_{i},z_{i})\) describe a point's three-dimensional position, and \(a_{i}\) denotes additional attributes such as reflectance. According to sensor scanning geometry, point \(\mathbf{p}_{i}\) is projected to the continuous location \(\left( u_{i},v_{i} \right)\) in a two-dimensional range image:

\begin{equation}
\begin{pmatrix}
u_i \\[4pt]
v_i
\end{pmatrix}
=
\begin{pmatrix}
\frac{1}{2}\left[1-\operatorname{atan2}(y_i,x_i)
\pi^{-1}\right]W \\[6pt]
\left[1-\left(\arcsin(z_i d_i^{-1})
+\left|\varphi_{\mathrm{down}}\right|\right)
\varphi^{-1}\right]H
\end{pmatrix},
\label{eq:p38m0}
\end{equation}

\noindent where \(W\) and \(H\) are the width and height of the range image, respectively. The Euclidean distance from a point to the sensor origin is \(d_{i} = \sqrt{x_{i}^{2} + y_{i}^{2} + z_{i}^{2}}\). The upper and lower vertical field-of-view angles are denoted by \(\varphi_{\text{up}}\) and \(\varphi_{\text{down}}\), respectively, and the total vertical field of view is \(\varphi = \left| \varphi_{\text{up}} \right| + \left| \varphi_{\text{down}} \right|\). These coordinates establish the correspondence between the point domain and the range domain. However, differences in scanning sparsity and occlusion mean that some grid locations have no actual observations. Consequently, unobserved cells may participate in local feature aggregation, causing unreliable propagation of feature information between regions with valid observations and unobserved regions. To address this issue, we explicitly represent the observation-support state and provide observation-validity constraints for subsequent feature propagation, thereby reducing the interference of unobserved regions with local structural modeling.

We use a point-wise encoder with multilayer perceptrons (MLPs) to extract local geometric and attribute features \(\mathbf{f}_{p,i}^{\text{enc}}\) for each point. We then aggregate the point-wise features within each projected cell using both max pooling and average pooling to obtain the corresponding cell-level feature representation \(\mathbf{f}_{r,uv}\):

\begin{equation}
\mathbf{f}_{r,uv}
=
\Phi_{\mathrm{enc}}\!\left(
\left[
\underset{i\in G_{uv}}{\max}\,
\mathbf{f}_{p,i}^{\mathrm{enc}}
\;\middle\|\;
\underset{i\in G_{uv}}{\operatorname{mean}}\,
\mathbf{f}_{p,i}^{\mathrm{enc}}
\right]
\right),
\label{eq:p41m0}
\end{equation}

\noindent where \(G_{uv}\) denotes the index set of points projected onto the grid cell \((u,v)\). The operators \(\max(\cdot)\) and \(\operatorname{mean}(\cdot)\) denote channel-wise max pooling and average pooling, respectively. The notation \([\cdot\|\cdot]\) represents channel-wise concatenation, and \(\Phi_{\mathrm{enc}}(\cdot)\) denotes a channel compression mapping. The cell-level features are assigned to a two-dimensional range grid according to the discrete coordinates of the corresponding projected cells, producing the range-feature map \(\mathbf{F}_{r}^{0} \in \mathbb{R}^{B \times C_{0} \times H \times W}\). The set of valid positions is then defined from the discrete coordinates of occupied projection cells as \(\Omega_{0} = \left\{ \left( u,v \right) \mid G_{uv} \neq \varnothing \right\}\), and the binary occupancy map is defined by:

\begin{equation}
M_{0}\left( 1,u,v \right) = \left\{ \begin{matrix}
1, & \left( u,v \right) \in \Omega_{0}, \\
0, & \left( u,v \right) \notin \Omega_0 \\
\end{matrix} \right..
\label{eq:p43m0}
\end{equation}

By explicitly encoding the observation state of each projection cell, this occupancy-aware representation removes the ambiguity between unobserved locations and zero-valued feature responses, reducing misleading responses when invalid observations participate in feature propagation.

\subsection{Mask-aware wavelet refinement mechanism}\label{sec:p45}

Section~3.2 explicitly represents the observation state at each range-image location using an occupancy map. However, effectively incorporating this information into the feature update process remains key to improving feature modeling in sparsely projected regions. To this end, we propose the MAWR mechanism, which refines features through an occupancy-constrained residual connection.

To balance structural supplementation and unstable-response suppression when updating range features \(\mathbf{F}_{r}^{0}\), we use a differentiated modulation strategy. The range features \(\mathbf{F}_{r}^{0}\) are first mapped into a frequency-refinement feature space and decomposed into subbands using orthogonal Haar wavelets. Meanwhile, \(2 \times 2\) average pooling is applied to the occupancy map \(\mathbf{M}_{0}\) to obtain the local support ratio \({\overline{\mathbf{M}}}_{0}\) at subband resolution. Compared with direct binary gating, this ratio describes different local occupancy levels and reduces discontinuities in feature updates at occupancy boundaries.

Subsequently, for the low-frequency approximation subband, a \(3 \times 3\) convolution generates a low-frequency feature correction, whose update strength is regulated by the local observation-support ratio to limit structural supplementation without sufficient observational evidence. The high-frequency detail subbands are modulated by learnable suppression coefficients to reduce the interference of unstable details caused by sparse scanning and locally incomplete observations with feature representation. The subband updates are given by:

\begin{align}
f_{\mathrm{LL}}^{+}
&= f_{\mathrm{LL}}
+ \alpha\overline{\mathbf{M}}_{0}
\odot \mathrm{Conv}_{3\times3}
\left(f_{\mathrm{LL}}\right),
\label{eq:p49m0}\\
f_{k}^{+}
&= \left(\mathbf{1}
- \beta_{k}\odot\overline{\mathbf{M}}_{0}\right)
\odot f_{k},
\label{eq:p50m0}
\end{align}

\noindent where \(\odot\) denotes element-wise multiplication and \(\alpha\) controls the low-frequency update. Each detail subband \(k \in \{\text{LH},\text{HL},\text{HH}\}\) has a suppression coefficient \(\beta_k\), defined as \(\beta_k = \operatorname{clip}(\theta_k,0,1)\), where \(\theta_k\) is a learnable parameter. Thus, \(0 \leq \beta_k \leq 1\). The superscript \(+\) marks the updated subbands.

After occupancy modulation of the subbands, MAWR obtains the refined spatial features \(\mathbf{F}_{\text{ref}}\) through the inverse Haar wavelet transform and computes the difference between \(\mathbf{F}_{\text{ref}}\) and the spatial features \(\mathbf{F}_{w}\) reconstructed from the original subbands to extract the feature increment produced by frequency modulation. Subsequently, this increment is mapped back to the original channel space and constrained using the binary occupancy map at the original resolution. Finally, the refined range features \(\mathbf{F}_{r}^{0,+}\) are obtained through a residual connection. The feature reconstruction and residual update are formulated as follows:

\begin{equation}
\left\{
\begin{aligned}
\mathbf{F}_{\text{ref}}
  &= \mathcal{D}^{-1}\bigl(f_{\text{LL}}^{+}, \{f_{k}^{+}\}\bigr), \\
\mathbf{F}_{w}
  &= \mathcal{D}^{-1}\bigl(f_{\text{LL}}, \{f_{k}\}\bigr), \\
\mathbf{F}_{r}^{0,+}
  &= \mathbf{F}_{r}^{0} + \mathbf{M}_{0} \odot
     \Phi_{\text{out}}^{M}\bigl(\mathbf{F}_{\text{ref}} - \mathbf{F}_{w}\bigr),
\end{aligned}
\right.
\label{eq:p53m0}
\end{equation}

\noindent where \(\Phi_{\text{out}}^{M}\) denotes the output channel mapping. This reduces the disruption of existing semantic representations by the module and enables MAWR to focus more specifically on local frequency distortions caused by projection sparsity.

\subsection{Anisotropic wavelet context module}\label{sec:p57}

As the refined features are progressively downsampled, semantic discrimination becomes increasingly dependent on multiscale context. To this end, we propose the anisotropic wavelet context (AWC) module to distinguish between global structures and local details at different scales and to adapt context aggregation to the scanning topology and actual observation distribution of range images.

Two-dimensional wavelet decomposition typically employs a uniform directional decomposition strategy, making it difficult to fully accommodate the differences in scanning topology along different axes of LiDAR range images. To accommodate these axial differences, AWC applies a channel mapping to the range image features \(F_{r}^{s}\) at stage \(s\) to obtain the features \(F_{w}^{s}\) to be decomposed and sets the number of decomposition levels separately for the two directions as follows:

\begin{equation}
\mathbf{L}^{\left( s \right)} = \left( L_{v}^{\left( s \right)},L_{h}^{\left( s \right)} \right),
\label{eq:p60m0}
\end{equation}

\noindent where \(L_{v}^{\left( s \right)}\) and \(L_{h}^{\left( s \right)}\) denote the decomposition depths in the vertical and horizontal directions, respectively. Meanwhile, a fixed decomposition depth would cause the spatial support to expand continuously with downsampling, leading to the mixing of local details and weakening the ability to distinguish small objects and class boundaries. To avoid this, AWC adjusts the decomposition depth at each stage according to the cumulative downsampling factor \(d_{s}\) and introduces additional vertical scale expansion for deeper stages as follows:

\begin{equation}
L_{v}^{\left( s \right)} = b_{v} - {\log_{2}d}_{s} + \delta,\qquad L_{h}^{\left( s \right)} = b_{h} - {\log_{2}d}_{s},
\label{eq:p62m0}
\end{equation}

\noindent where \(b_{v}\) and \(b_{h}\) are the baseline vertical and horizontal decomposition depths, respectively, and \(\delta \in \{0,1\}\) is a preset increment in vertical depth. When \(\delta=1\), the vertical coverage remains unchanged in the first two stages and is further expanded in subsequent stages to aggregate structural information over a wider vertical range. The term \(- {\log_{2}d}_{s}\) compensates for scale changes caused by downsampling in the backbone, ensuring consistent horizontal coverage across all stages.

In addition, to align the decomposition boundaries with the scanning structure, we apply circular padding to the range image features \(F_{r}^{s}\) along the horizontal axis to preserve the adjacency between the first and last columns after azimuth unfolding, and reflection padding along the vertical axis to accommodate the boundaries of the limited scanning field of view. After the inverse transform, the features are cropped to their original dimensions. AWC adaptively selects the decomposition scheme for the padded features \(F_{w}^{s}\) according to the current decomposition level along each axis, thereby further expanding the contextual receptive field along one axis while maintaining the scale along the axis for which decomposition has been completed.

Subsequently, the modulated approximation features and the detail features at each level are progressively reconstructed in the reverse order of decomposition to obtain the contextual features \(\widetilde{\mathbf{F}}_{w}^{s}\). After channel mapping, these features are fused with the stage input \(\mathbf{F}_{r}^{s}\) to obtain the fused contextual features \(\mathbf{F}_{c}^{s}\). Subsequently, the occupancy map \(\mathbf{M}_{s}\) constrains the residual update to valid observation locations, yielding the updated range features \(\mathbf{F}_{r}^{s,+}\):

\begin{equation}
\left\{
\begin{aligned}
\mathbf{F}_{c}^{s}
  &= G_{s}\bigl([\mathbf{F}_{r}^{s} \|
     \Phi_{\mathrm{out}}^{(s)}(\widetilde{\mathbf{F}}_{w}^{s})]\bigr), \\
\mathbf{F}_{r}^{s,+}
  &= \mathbf{F}_{r}^{s}
     + \tanh(\gamma_{s})\,
     \mathbf{M}_{s} \odot \mathbf{F}_{c}^{s},
\end{aligned}
\right.
\label{eq:p66m0}
\end{equation}
\noindent where \(G_{s}\) denotes the fusion mapping at stage \(s\), and \(\gamma_{s}\) is a learnable parameter that controls the residual update strength. This enables deep features to aggregate multiscale context according to the axial structure of range images, facilitating the discrimination of object structures and adjacent class boundaries.

\subsection{Training objectives}\label{sec:p67}

During semantic decoding, the network extracts the corresponding range features based on the projected location of each point and fuses them with the point-domain features. The fused features are then passed through a multilayer perceptron and a classification layer to obtain prediction scores for each semantic class. The main decoding head is jointly optimized using the cross-entropy loss $\mathcal{L}_{\text{CE}}$ and the Lov\'asz loss $\mathcal{L}_{\text{Lov}}$, with the objective:

\begin{equation}
\mathcal{L}_{\text{main}} = \lambda_{\text{CE}}\mathcal{L}_{\text{CE}} + \lambda_{\text{Lov}}\mathcal{L}_{\text{Lov}},
\label{eq:p69m0}
\end{equation}
\noindent where \(\lambda_{\text{CE}}\) and \(\lambda_{\text{Lov}}\) are the weights of the cross-entropy and Lov\'asz losses, respectively.

To provide semantic supervision to range features at different stages, the network also introduces intermediate auxiliary semantic supervision. Auxiliary predictions use cross-entropy loss \(\mathcal{L}_{\text{CE}}\), Lov\'asz loss \(\mathcal{L}_{\text{Lov}}\), and boundary loss \(\mathcal{L}_{B}\). The overall training objective is defined as follows:

\begin{equation}
\mathcal{L} = \mathcal{L}_{\text{main}} + \sum_{s = 1}^{S}\lambda_{s}\left( \mathcal{L}_{\text{CE}}^{\left( s \right)} + \lambda_{\text{Lov}}\mathcal{L}_{\text{Lov}}^{\left( s \right)} + \lambda_{B}\mathcal{L}_{B}^{\left( s \right)} \right),
\label{eq:p71m0}
\end{equation}
\noindent where \(S\) is the number of auxiliary supervision stages, \(\lambda_{s}\) weights the loss of auxiliary branch \(s\), and \(\lambda_{B}\) weights the boundary loss. Joint main-task and multistage auxiliary supervision produces more stable point cloud semantic labels.

\FloatBarrier

\section{Experimental settings}\label{sec:p73}

\subsection{Datasets and data splits}\label{sec:p74}

\subsubsection{Datasets}\label{sec:p75}

To evaluate performance under different scanning devices and scene conditions, we conduct experiments on two public LiDAR semantic segmentation datasets, SemanticKITTI~\cite{behley2019semantickitti} and nuScenes~\cite{caesar2020nuscenes}. SemanticKITTI provides point-wise annotations for the odometry sequences of the KITTI~\cite{geiger2012ready} benchmark. The scans were acquired using a Velodyne HDL-64E sensor in different road scenes in Karlsruhe, Germany, with a vertical field of view of \(\left\lbrack - 25^{\circ},3^{\circ} \right\rbrack\). It includes static backgrounds and dynamic road users in urban roads, residential areas, and other road environments. Sequences 00 to 07, 09, and 10 form the training set with 19130 frames, while sequence 08 forms the validation set with 4071 frames. The official protocol maps the original annotations to 19 semantic classes for single-scan point cloud segmentation evaluation. The nuScenes dataset is a multimodal dataset for autonomous driving, using a Velodyne HDL-32E LiDAR sensor with a vertical field of view of \(\left\lbrack - 30^{\circ},10^{\circ} \right\rbrack\). Data were collected on urban roads in Boston, USA, and Singapore. Following the official split, the training set contains 700 driving scenes with 28130 frames, and the validation set contains 150 driving scenes with 6,019 frames. The dataset provides point-wise semantic annotations, and its official LiDAR semantic segmentation benchmark maps the original annotations to 16 evaluation classes~\cite{fong2022panoptic}.

\subsubsection{Evaluation metrics}\label{sec:p77}

Semantic segmentation performance is evaluated using intersection over union (IoU), mean intersection over union (mIoU), and mean class accuracy (mAcc). For class \(c\), IoU is defined as:

\begin{equation}
\text{IoU}_{c} = \frac{TP_{c}}{TP_{c} + FP_{c} + FN_{c}},
\label{eq:p79m0}
\end{equation}

\noindent where \(TP_{c}\), \(FP_{c}\), and \(FN_{c}\) denote the numbers of true positives, false positives, and false negatives for class \(c\), respectively. We average IoU over the \(C\) valid semantic classes to obtain:

\begin{equation}
mIoU = \frac{1}{C}\sum_{c = 1}^{C}\text{IoU}_{c}.
\label{eq:p81m0}
\end{equation}

Mean class accuracy is defined as:

\begin{equation}
mAcc = \frac{1}{C}\sum_{c = 1}^{C}\frac{TP_{c}}{TP_{c} + FN_{c}}.
\label{eq:p83m0}
\end{equation}

IoU measures the overlap between predictions and ground-truth annotations for an individual class. mIoU evaluates the average overlap quality across all classes, while mAcc reflects the average recognition accuracy of the different classes.

\subsubsection{Implementation details}\label{sec:p85}

According to the sensor field of view of each dataset, the input range-image resolutions are set to \(\left( 64 \times 1024 \right)\) for SemanticKITTI and \(\left( 32 \times 512 \right)\) for nuScenes. During feature encoding, the model constructs auxiliary geometric features, such as distances and cluster centers, based on point coordinates and reflectance values, and compresses the regional features to \(20\) dimensions before feeding them into the backbone network. The backbone adopts a four-stage ResNet-34~\cite{he2016deep} architecture. For both datasets, the training batch size is set to \(4\). We use the AdamW~\cite{loshchilov2019decoupled} optimizer with an initial learning rate of \(1 \times 10^{-3}\) and a weight decay of \(0.01\), together with a OneCycle~\cite{smith2019super} learning rate schedule. The model is trained for \(150{,}000\) iterations on both SemanticKITTI and nuScenes. All experiments are conducted on a single NVIDIA GeForce RTX 4090 GPU.

\subsection{Quantitative results}\label{sec:p87}

To comprehensively evaluate the semantic segmentation performance of RVWNet, we compare it with a range of representative state-of-the-art point cloud segmentation methods on the SemanticKITTI and nuScenes validation sets and analyze its overall and class-level segmentation performance using overall mIoU and per-class IoU, respectively. Meanwhile, we assess the computational efficiency of the model in terms of single-frame inference latency and parameter count on SemanticKITTI. The experimental results show that RVWNet achieves competitive segmentation performance and demonstrates a favorable balance between accuracy and computational cost.

\begin{table}[!t]

\caption{Comparison of mIoU and per-class IoU for 19 semantic classes on the SemanticKITTI validation set. All scores are percentages (\%). The best and second-best scores are indicated in bold and underlined, respectively.}\label{tab:1}
\centering
\fontsize{8pt}{10pt}\selectfont
\setlength{\tabcolsep}{1.6pt}
\renewcommand{\arraystretch}{1.13}
\begin{tabular*}{\linewidth}{@{\extracolsep{\fill}}lrrrrrrrrrrr@{}}
\toprule
Method & mIoU & car & bi.cle & mt.cle & truck & oth.v. & pers. & b.clst & m.clst & road & park. \\
\midrule
RangeNet++~\cite{milioto2019rangenet} & 52.8 & 91.0 & 25.0 & 47.1 & 40.7 & 25.5 & 45.2 & 62.9 & 0.0 & 93.8 & 46.5 \\
SqueezeSegV3~\cite{xu2020squeezesegv3} & 53.3 & 87.1 & 34.3 & 48.6 & 47.5 & 47.1 & 58.1 & 53.8 & 0.0 & 95.3 & 43.1 \\
SalsaNext~\cite{cortinhal2020salsanext} & 55.8 & 86.2 & 39.4 & 42.0 & 77.7 & 42.0 & 62.1 & 68.3 & 0.0 & 94.3 & 42.2 \\
RangeViT~\cite{ando2023rangevit} & 60.9 & 94.7 & 44.1 & 61.4 & 71.9 & 37.7 & 65.3 & 75.5 & 0.0 & 95.5 & 48.4 \\
CENet~\cite{cheng2022cenet} & 60.6 & 91.6 & 42.4 & 61.7 & 82.4 & 63.5 & 64.4 & 76.6 & 0.0 & 93.0 & 50.3 \\
SFCNet~\cite{zheng2024spherical} & 62.9 & 92.7 & 45.0 & 60.3 & 85.0 & 50.2 & 73.3 & 83.0 & 0.0 & 94.8 & 42.0 \\
RangeSAM~\cite{kuhn2026rangesam} & 60.9 & 91.7 & 42.0 & 44.3 & 41.2 & 36.1 & 55.9 & 54.4 & \underline{30.2} & 92.2 & \textbf{67.5} \\
HARP-NeXt~\cite{abouhaidar2025harp} & 65.1 & 95.5 & 50.6 & 59.4 & 71.8 & 50.7 & 67.0 & 78.5 & \textbf{39.4} & 95.4 & 50.9 \\
RangeRet~\cite{mosco2026revisiting} & 65.7 & 93.6 & 47.2 & 65.3 & 89.9 & 69.1 & 73.0 & 83.7 & 0.0 & 94.8 & 54.1 \\
FRNet~\cite{xu2025frnet} & 67.6 & \underline{97.2} & 53.3 & 72.9 & 81.5 & 72.9 & 77.2 & 90.8 & 0.2 & \underline{95.9} & 53.7 \\
MFINet~\cite{ma2026mfinet} & 67.7 & 96.9 & 56.0 & \textbf{79.0} & \textbf{92.4} & 68.0 & 75.5 & \textbf{94.4} & 0.0 & 93.6 & 49.6 \\
FARVNet~\cite{chen2025farvnet} & 68.5 & 97.0 & 54.2 & 75.9 & 89.6 & 72.6 & 76.0 & 90.1 & 0.0 & 95.7 & \underline{56.9} \\
LERPNet~\cite{guo2026lerpnet} & \underline{70.1} & \textbf{97.6} & \textbf{58.4} & 74.3 & \underline{91.9} & \underline{75.0} & \underline{79.1} & 91.7 & 0.1 & \textbf{96.8} & 55.9 \\
\midrule
RVWNet & \textbf{70.4} & \underline{97.2} & \underline{57.8} & \underline{76.1} & 85.1 & \textbf{77.0} & \textbf{81.6} & \underline{92.6} & 0.4 & \underline{95.9} & 56.0 \\
\bottomrule
\end{tabular*}
\par\medskip
\begin{tabular*}{\linewidth}{@{\extracolsep{\fill}}lrrrrrrrrrr@{}}
\toprule
Method & mIoU & sidew. & oth.g & build. & fence & veget. & trunk & terra. & pole & traff. \\
\midrule
RangeNet++ & 52.8 & 81.9 & 0.0 & 85.8 & 54.2 & 84.2 & 52.9 & 72.7 & 53.2 & 40.0 \\
SqueezeSegV3 & 53.3 & 78.2 & 0.3 & 78.9 & 53.2 & 82.3 & 55.5 & 70.4 & 46.3 & 33.2 \\
SalsaNext & 55.8 & 80.0 & 4.1 & 80.0 & 48.4 & 80.3 & 57.9 & 64.2 & 46.6 & 44.5 \\
RangeViT & 60.9 & 83.1 & 0.0 & 88.3 & 60.0 & 86.3 & 65.3 & 72.7 & 63.1 & 42.7 \\
CENet & 60.6 & 72.7 & 0.1 & 85.0 & 54.4 & 84.1 & 61.0 & 70.3 & 55.2 & 42.8 \\
SFCNet & 62.9 & 81.7 & 8.4 & 88.8 & 50.5 & 86.4 & \underline{68.4} & 71.9 & 64.6 & 47.9 \\
RangeSAM & 60.9 & 77.2 & \textbf{28.6} & 89.8 & 62.8 & 84.5 & 66.9 & 69.8 & 58.9 & \textbf{62.4} \\
HARP-NeXt & 65.1 & 82.7 & 5.3 & 88.5 & 61.4 & 86.9 & 67.1 & 73.2 & 62.2 & 50.7 \\
RangeRet & 65.7 & 81.3 & 15.8 & 87.3 & 59.8 & 86.0 & 64.3 & 72.8 & 60.4 & 50.1 \\
FRNet & 67.6 & 83.9 & 9.0 & 90.5 & 65.9 & 87.0 & 66.8 & 72.6 & 64.0 & 47.9 \\
MFINet & 67.7 & 81.3 & 0.0 & 91.0 & 63.8 & \textbf{89.1} & 64.3 & \textbf{77.2} & 64.7 & 49.6 \\
FARVNet & 68.5 & 83.4 & 22.7 & 89.8 & 62.3 & 87.0 & 65.9 & 73.0 & 63.2 & 47.1 \\
LERPNet & \underline{70.1} & \textbf{84.3} & 16.8 & \textbf{92.4} & \textbf{67.8} & \textbf{89.1} & \textbf{68.9} & 74.3 & \underline{66.5} & 49.8 \\
\midrule
RVWNet & \textbf{70.4} & \underline{84.1} & \underline{25.1} & \underline{91.4} & \underline{67.4} & \underline{88.1} & \underline{68.4} & \underline{75.2} & \textbf{68.0} & \underline{51.0} \\
\bottomrule
\end{tabular*}
\end{table}

\begin{table}[!t]

\caption{Comparison of mIoU and per-class IoU for 16 semantic classes on the nuScenes validation set. All scores are percentages (\%). The best and second-best scores are indicated in bold and underlined, respectively.}\label{tab:2}
\centering
\fontsize{8pt}{10pt}\selectfont
\setlength{\tabcolsep}{1.6pt}
\renewcommand{\arraystretch}{1.13}
\begin{tabular*}{\linewidth}{@{\extracolsep{\fill}}lrrrrrrrrr@{}}
\toprule
Method & mIoU & barrier & bi.cle & bus & car & const.v. & mt.cle & pers. & traff.c. \\
\midrule
RangeNet++~\cite{milioto2019rangenet} & 65.5 & 66.0 & 21.3 & 77.2 & 80.9 & 30.2 & 66.8 & 69.6 & 52.1 \\
SalsaNext~\cite{cortinhal2020salsanext} & 72.0 & 74.8 & 34.1 & 85.9 & 88.4 & 42.2 & 72.4 & 72.2 & 63.1 \\
RangeViT~\cite{ando2023rangevit} & 75.2 & 75.5 & 40.7 & 88.3 & 90.1 & 49.3 & 79.3 & 77.2 & 66.3 \\
AMVNet~\cite{liong2020amvnet} & 76.1 & \textbf{79.8} & 32.4 & 82.2 & 86.4 & \textbf{62.5} & 81.9 & 75.3 & \underline{72.3} \\
RPVNet~\cite{xu2021rpvnet} & 77.6 & 78.2 & 43.4 & 92.7 & \textbf{93.2} & 49.0 & \underline{85.7} & \underline{80.5} & 66.0 \\
RangeFormer~\cite{kong2023rethinking} & \underline{78.0} & 78.0 & \underline{45.2} & 94.0 & \underline{92.9} & 58.7 & 83.9 & 77.9 & 69.1 \\
WaffleAndRange~\cite{fusaro2024exploiting} & 77.6 & \underline{78.5} & \textbf{49.6} & 91.8 & 87.6 & 52.7 & \textbf{86.7} & \textbf{82.2} & 70.1 \\
SFCNet~\cite{zheng2024spherical} & 75.9 & 76.7 & 40.4 & 89.5 & 91.3 & 46.7 & 82.0 & 78.1 & 65.8 \\
FRNet~\cite{xu2025frnet} & 76.1 & 77.2 & 39.5 & 93.4 & 88.6 & 52.1 & 81.4 & 75.1 & 65.7 \\
HARP-NeXt~\cite{abouhaidar2025harp} & 77.1 & 76.2 & 37.5 & 94.2 & 91.1 & \underline{60.8} & 59.5 & 75.9 & \textbf{73.7} \\
FARVNet~\cite{chen2025farvnet} & 77.8 & 77.8 & 42.1 & \underline{94.5} & 91.8 & 54.9 & 84.5 & 77.0 & 66.7 \\
Range-FDSeg~\cite{tan2026range} & 74.3 & 76.1 & 41.4 & 90.9 & 84.2 & 48.3 & 81.2 & 74.1 & 62.4 \\
FLARES~\cite{yang2026flares} & 76.6 & 77.6 & 43.5 & 92.9 & 88.1 & 56.5 & 79.5 & 77.7 & 65.3 \\
\midrule
RVWNet & \textbf{78.3} & 77.8 & 42.7 & \textbf{94.9} & 90.7 & 59.3 & 84.6 & 77.9 & 68.2 \\
\bottomrule
\end{tabular*}
\par\medskip
\begin{tabular*}{\linewidth}{@{\extracolsep{\fill}}lrrrrrrrrr@{}}
\toprule
Method & mIoU & trailer & truck & drive.s. & oth.g & sidew. & terra. & manm. & veget. \\
\midrule
RangeNet++ & 65.5 & 54.2 & 72.3 & 94.1 & 66.6 & 63.5 & 70.1 & 83.1 & 79.8 \\
SalsaNext & 72.0 & 61.3 & 76.5 & 96.0 & 70.8 & 71.2 & 71.5 & 86.7 & 84.4 \\
RangeViT & 75.2 & 65.2 & 80.0 & 96.4 & 71.4 & 73.8 & 73.8 & 89.9 & 87.2 \\
AMVNet & 76.1 & \textbf{83.5} & 65.1 & \underline{97.4} & 67.0 & \underline{78.8} & 74.6 & \underline{90.8} & 87.9 \\
RPVNet & 77.6 & 66.9 & 84.0 & 96.9 & 73.5 & 75.9 & \underline{76.6} & 90.6 & \textbf{88.9} \\
RangeFormer & \underline{78.0} & 63.7 & \textbf{85.6} & 96.7 & 74.5 & 75.1 & 75.3 & 89.1 & 87.5 \\
WaffleAndRange & 77.6 & 67.2 & 79.7 & 97.0 & 74.7 & 76.8 & 74.9 & 87.5 & 85.0 \\
SFCNet & 75.9 & 69.4 & 80.6 & 96.6 & 71.6 & 74.5 & 74.9 & 89.0 & 87.5 \\
FRNet & 76.1 & 66.2 & 79.7 & 96.8 & \underline{75.3} & 75.4 & 75.9 & 88.4 & 85.4 \\
HARP-NeXt & 77.1 & 65.0 & 84.8 & \textbf{97.7} & \textbf{75.9} & \textbf{79.4} & \textbf{83.3} & \textbf{91.0} & \underline{88.0} \\
FARVNet & 77.8 & 70.2 & \underline{85.4} & 97.0 & 74.6 & 76.4 & 75.9 & 89.2 & 87.4 \\
Range-FDSeg & 74.3 & 67.1 & 80.0 & 93.3 & 71.3 & 73.7 & 73.0 & 87.0 & 85.2 \\
FLARES & 76.6 & 67.0 & 83.1 & 96.6 & 72.8 & 75.0 & 74.5 & 88.5 & 86.8 \\
\midrule
RVWNet & \textbf{78.3} & \underline{74.0} & 84.0 & 96.9 & 73.1 & 75.9 & 75.4 & 89.7 & 87.8 \\
\bottomrule
\end{tabular*}
\end{table}

Tables~\ref{tab:1} and~\ref{tab:2} show that RVWNet achieves the highest mIoU among the publicly reported state-of-the-art methods on the SemanticKITTI and nuScenes validation sets, with scores of 70.4\% and 78.3\%, respectively. On SemanticKITTI, RVWNet outperforms the second-best method, LERPNet, by 0.3 percentage points and achieves the highest IoU scores for the other-vehicle and person classes, at 77.0\% and 81.6\%, respectively. On nuScenes, its mIoU is 0.3 percentage points higher than that of RangeFormer, and its IoU for the bus class reaches 94.9\%, also the highest result. Compared with existing methods, which mainly propagate features through conventional range-image neighborhoods, RVWNet preserves valid local information according to the actual observation distribution, reducing the interference of responses without observation support with local features. It also organizes surrounding structural information according to scanning direction and hierarchical scale, enabling target details and surrounding structural information to be used jointly while mitigating structural mismatches caused by uniform spatial associations. As a result, categories such as vehicles, pedestrians, and buses, which are susceptible to sparse observations, occlusion, and local structural similarity, receive more informative cues for discrimination. This enables RVWNet to maintain strong overall segmentation performance on both datasets and achieve leading results in several important classes.

\begin{figure}[!htbp]
\centering
\includegraphics[width=\linewidth]{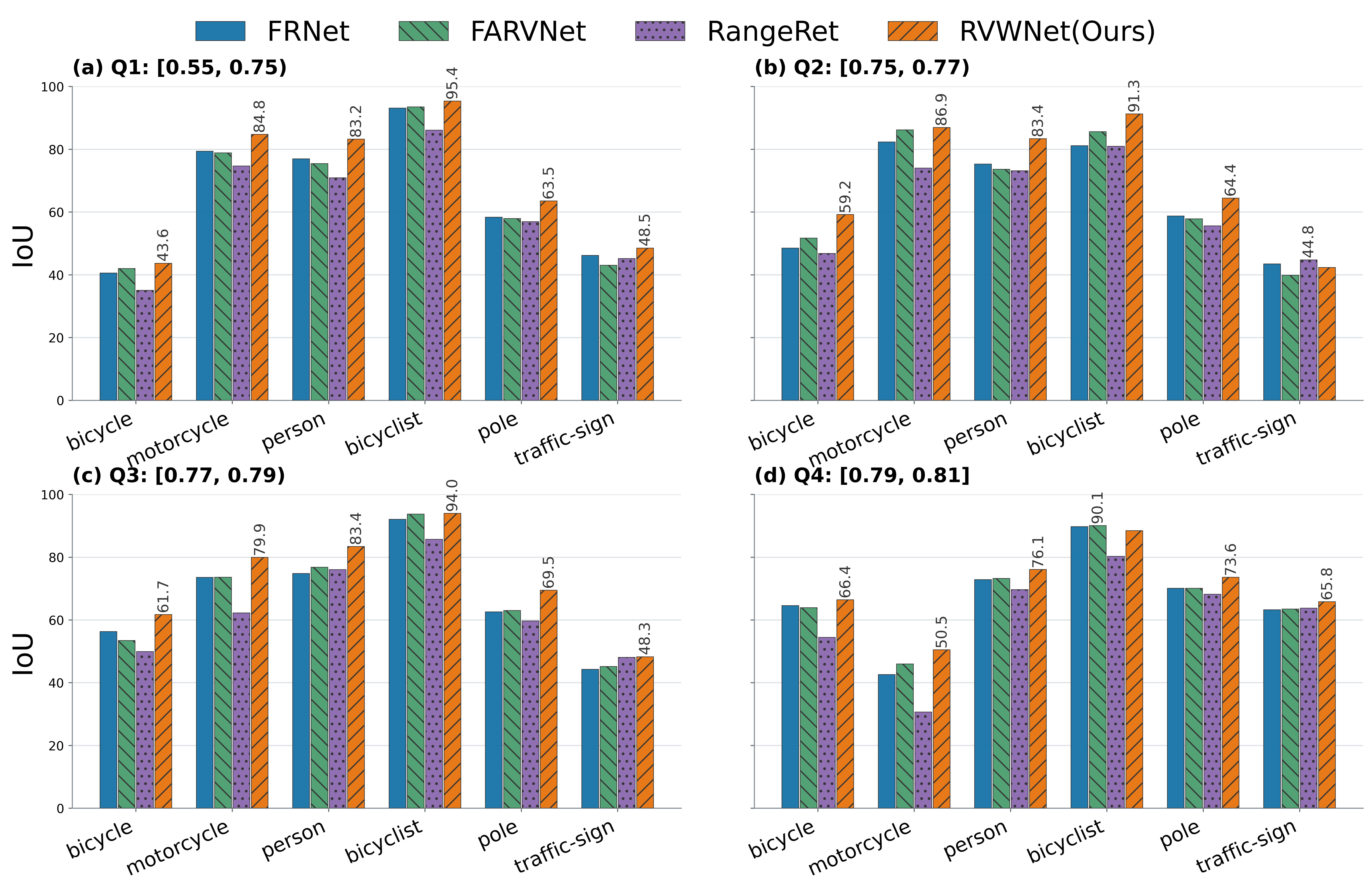}

\caption{IoU comparisons for small and thin objects across projection-occupancy quartiles. Occupancy is computed as the fraction of grid cells hit by valid points after uniformly projecting each point cloud frame onto a 64 by 1024 spherical grid. Q1 to Q4 denote the four quartile groups defined by occupancy.}\label{fig:4}
\end{figure}

Fig.~\ref{fig:4} compares the segmentation performance for small and thin objects at different projection occupancy levels on the SemanticKITTI validation set. Bicycles and motorcycles contain many fine, discontinuous structures, while pedestrians and poles occupy narrow projected regions in range images. The limited observed points cannot provide complete shape cues, and feature aggregation is more susceptible to interference from empty cells and surrounding background responses, making class discrimination more difficult. For these classes, RVWNet demonstrates better segmentation performance than FRNet, FARVNet, and RangeRet. In particular, it achieves the highest IoU for bicycle, motorcycle, person, and pole across Q1--Q4, and also outperforms the compared methods in segmentation accuracy for all evaluated classes in Q1, where occupancy is relatively low. RVWNet adjusts local feature updates according to actual observation support and accounts for axial structural differences in range images to associate surrounding valid observations across scales, providing additional contextual cues for discriminating objects with insufficient shape information. These results show that RVWNet maintains its segmentation advantage for small and thin objects across different projection occupancy conditions and retains good class recognition performance even in scenes with relatively limited observation coverage.
\begin{table}[!htbp]

\caption{Semantic segmentation performance across different projection regions on the SemanticKITTI validation set (mIoU, \%). We define four regions on a common range-image grid with coordinates \((u,v)\), where \(u\) indexes columns and \(v\) indexes rows. The azimuth regions are the seam \(\Omega_{\phi}^{\partial}\), \(u \in [0,32) \cup [992,1024)\) and the interior \(\Omega_{\phi}^{\circ}\), \(u \in [32,992)\). The vertical regions are the field-of-view boundary \(\Omega_{\theta}^{\partial}\), \(v \in [0,2) \cup [62,64)\) and the interior \(\Omega_{\theta}^{\circ}\), \(v \in [2,62)\). The best scores are shown in bold.}\label{tab:3}
\centering
{\footnotesize\setlength{\tabcolsep}{2pt}
\begin{tabular*}{\linewidth}{@{\extracolsep{\fill}}lcccc@{}}
\toprule
Method & \(\Omega_{\phi}^{\partial}\) & \(\Omega_{\phi}^{\circ}\) & \(\Omega_{\theta}^{\partial}\) & \(\Omega_{\theta}^{\circ}\) \\
\midrule
Valid classes & 19 & 19 & 17 & 19 \\
FARVNet~\cite{chen2025farvnet} & 62.3 & 68.1 & 68.6 & 67.7 \\
FRNet~\cite{xu2025frnet} & 61.3 & 67.2 & 65.6 & 66.8 \\
HARP-NeXt~\cite{abouhaidar2025harp} & 55.2 & 63.4 & 61.7 & 62.9 \\
RangeRet~\cite{mosco2026revisiting} & 58.6 & 65.8 & 64.0 & 65.4 \\
RangeViT~\cite{ando2023rangevit} & 59.4 & 60.7 & 59.3 & 60.5 \\
SFCNet~\cite{zheng2024spherical} & 63.3 & 62.8 & 60.5 & 62.7 \\
RVWNet (ours) & \textbf{64.4} & \textbf{70.2} & \textbf{70.4} & \textbf{69.8} \\
\bottomrule
\end{tabular*}}
\end{table}

To further examine segmentation performance at different axial projection locations, Table~\ref{tab:3} reports mIoU at the azimuth seam, the vertical field-of-view boundary, and their corresponding interior regions. RVWNet achieves the highest scores in all four regions. Its mIoU at the azimuth seam and vertical field-of-view boundary reaches 64.4\% and 70.4\%, exceeding the second-best methods by 1.1 and 1.8 percentage points, respectively. The improvements in the two interior regions are 2.1 and 2.1 percentage points, respectively. These results show that RVWNet maintains a segmentation advantage in boundary and interior regions along different axes, demonstrating its ability to accommodate axial structural differences in range images.

\begin{figure}[!htbp]
\centering
\includegraphics[width=\linewidth]{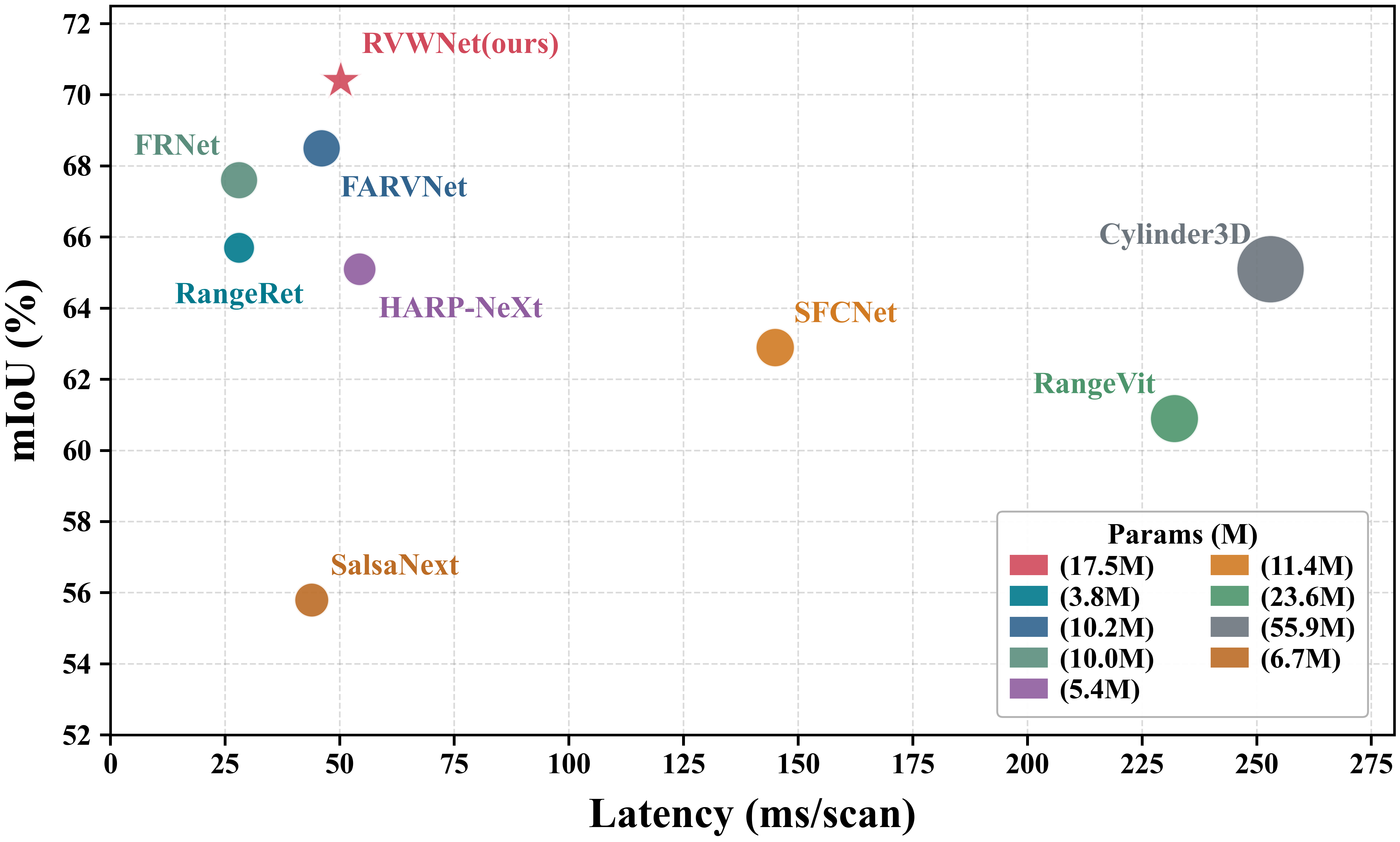}

\caption{Comparison of mIoU, single-scan inference latency, and parameter count on the SemanticKITTI validation set. Bubble sizes represent parameter counts. RVWNet provides a more favorable trade-off between accuracy and efficiency than the other models.}\label{fig:5}
\end{figure}

Fig.~\ref{fig:5} further compares segmentation accuracy, inference latency, and model size. With 17.5M parameters, RVWNet achieves the highest mIoU of 70.4\% among the methods shown in the figure, with a single-frame inference latency of 50.2~ms. Compared with FARVNet, RVWNet improves mIoU by 1.9 percentage points at the cost of a 4.2~ms increase in inference latency. Compared with HARP-NeXt, RVWNet improves mIoU by 5.3 percentage points and reduces inference latency by 4.1~ms. In addition, RVWNet achieves higher segmentation accuracy than both RangeViT and Cylinder3D with fewer parameters and lower inference latency. These results indicate that RVWNet achieves high segmentation accuracy while maintaining relatively low inference latency, demonstrating a competitive trade-off between accuracy and efficiency.

\FloatBarrier
\subsection{Qualitative results}\label{sec:p103}

\begin{figure}[!htbp]
\centering
\includegraphics[width=\linewidth]{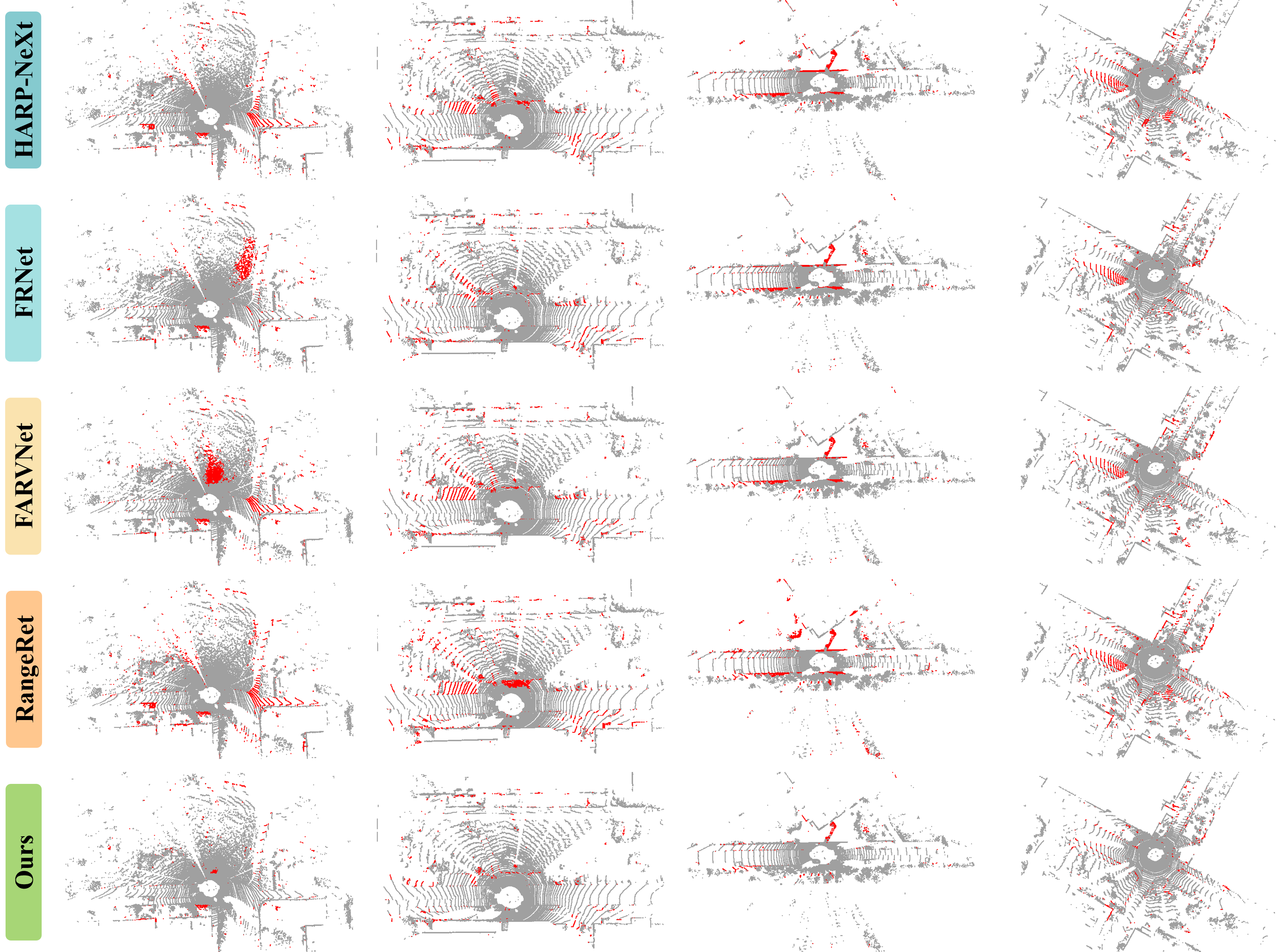}

\caption{Segmentation error comparisons in representative SemanticKITTI validation scenes. Each column corresponds to the same point cloud scene. Gray and red indicate correctly and incorrectly predicted points, respectively.}\label{fig:6}
\end{figure}

To visually assess the segmentation performance of RVWNet in real-world road scenes, we select representative scenes from the SemanticKITTI validation set for visual comparison. The results are shown in Fig.~\ref{fig:6}, covering T-junctions, straight roads, and four-way intersections. RangeRet, FARVNet, and FRNet exhibit clusters of misclassifications in some distant regions with occluded vegetation, and RangeRet and FARVNet also exhibit segmentation errors in sidewalks and parking areas. In contrast, RVWNet produces fewer misclassifications in these regions as well as in vegetation and fences near vehicles. Missing observations and local geometric similarities in these scenes make class discrimination more difficult. RVWNet incorporates actual observation support into feature updates and combines it with multiscale context adapted to the scanning directions. This enables RVWNet to suppress unreliable local responses while using surrounding structures to supplement semantic cues, thereby reducing class confusion in regions with incomplete observations or similar local structures.

\begin{figure}[!htbp]
\centering
\includegraphics[width=\linewidth]{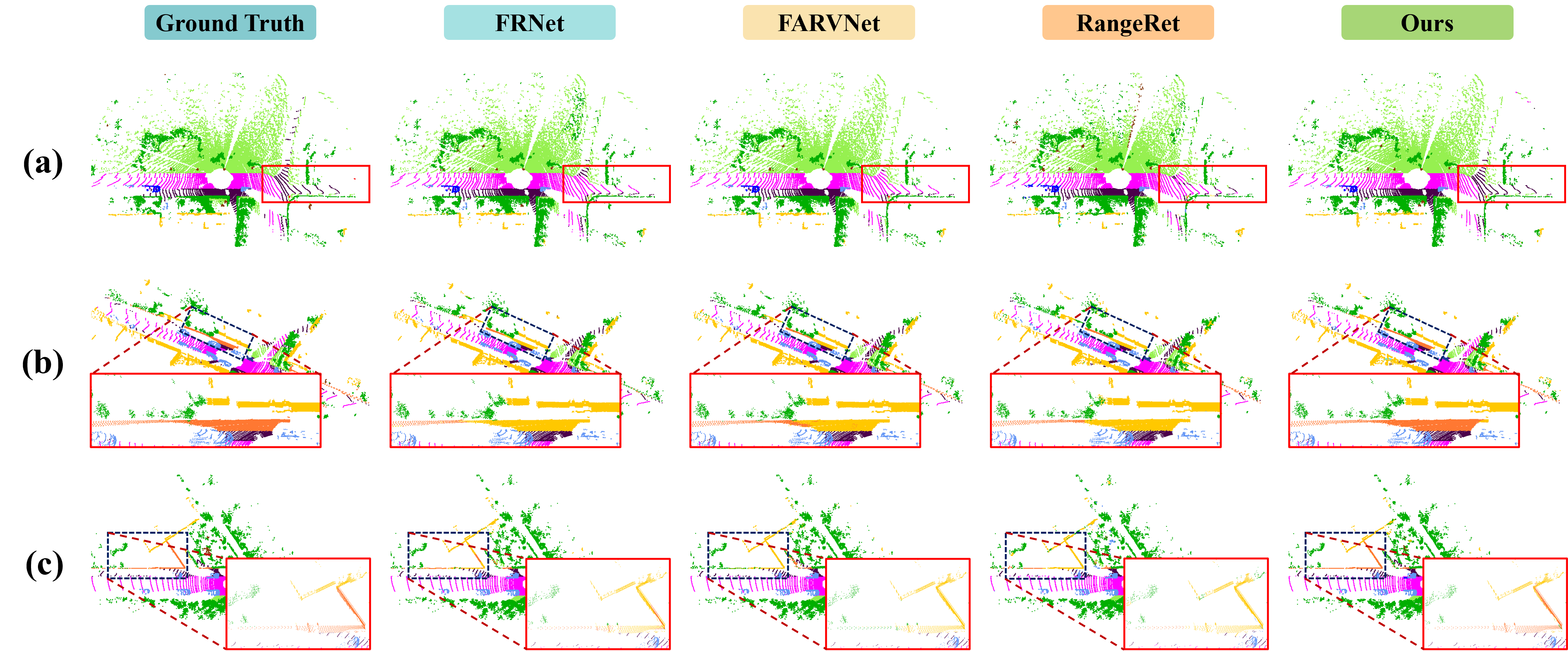}
\caption{Segmentation comparisons for adjacent semantic classes on the SemanticKITTI validation set. The rows show representative regions of roads and sidewalks, and fences and buildings, respectively.}\label{fig:7}
\end{figure}

Fig.~\ref{fig:7} compares the boundary regions of adjacent classes. As shown in (a), RVWNet achieves high accuracy in predicting the class boundary between sidewalks and roads, whereas RangeRet, FARVNet, and FRNet cannot correctly distinguish sidewalks from roads on continuous road surfaces. Furthermore, (b) and (c) show that the fence predictions are fragmented and that accurate segmentation cannot be achieved between fences and building walls. RVWNet predicts fences more completely and reduces class confusion between adjacent structures. This is due to the model's differentiated processing of low-frequency structures and directional details, which preserves the structural differences between adjacent classes while maintaining regional completeness.

\begin{figure}[!htbp]
\centering
\includegraphics[width=\linewidth]{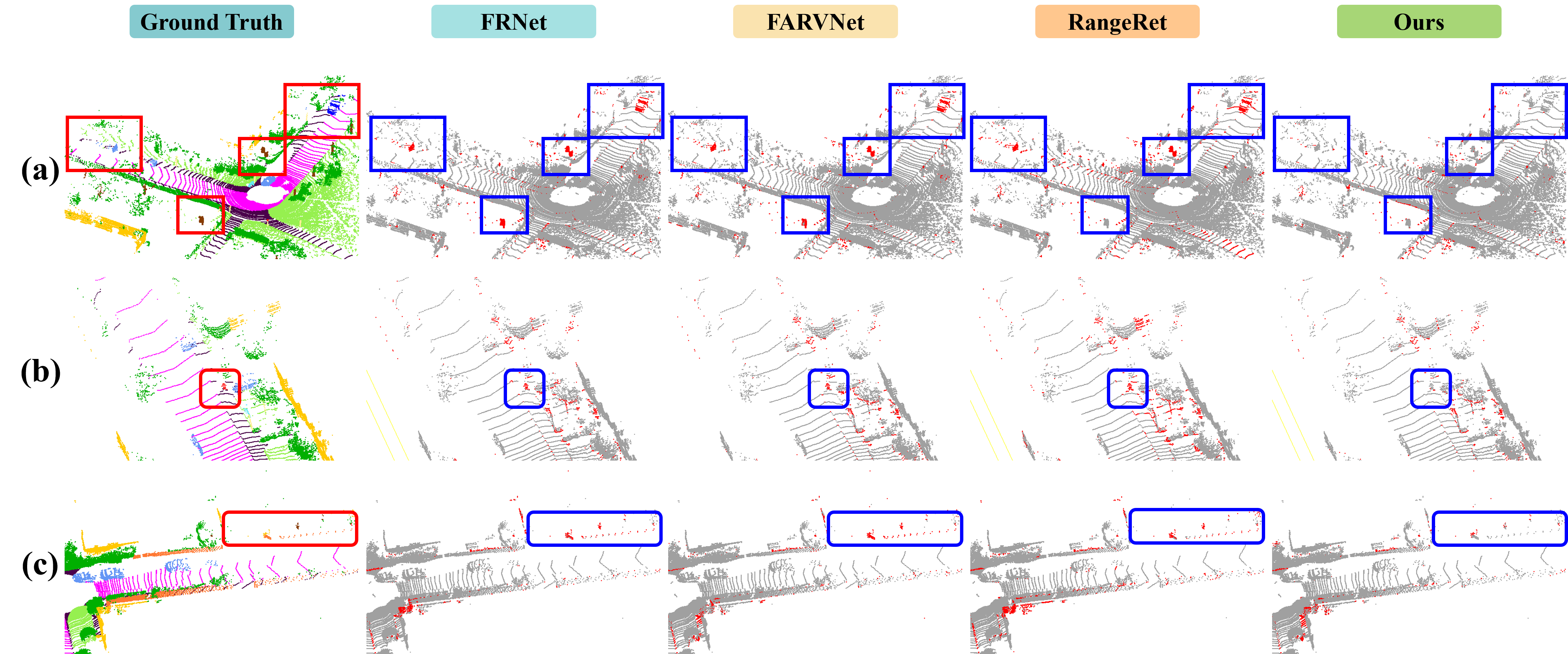}

\caption{Segmentation comparisons in sparsely observed target regions on the SemanticKITTI validation set. (a) Tree trunks and distant vehicles; (b) pedestrians; (c) distant sparse fences. Gray and red in the predictions indicate correctly and incorrectly classified points, respectively.}\label{fig:8}
\end{figure}

Beyond distinguishing adjacent class boundaries, accurately identifying vehicles, pedestrians, and other targets under sparse observations is also important. As shown in Fig.~\ref{fig:8}(a), FRNet and FARVNet produce more misclassifications around tree trunks and distant vehicles, while RVWNet maintains accurate segmentation for these objects. Similarly, in the pedestrian region in (b), RVWNet accurately distinguishes pedestrians. For the distant sparse fences in (c), its prediction retains a more complete class distribution. These targets consist of only a small number of discrete points. RVWNet adjusts feature updates according to actual observation distributions and relates them to surrounding valid structures, maintaining better target-class consistency in sparse regions.

\FloatBarrier
\subsection{Ablation studies}\label{sec:p114}

To evaluate the effectiveness of the designs in RVWNet, we conduct ablation studies on individual components and key configurations. Unless otherwise specified, all ablations are conducted on the SemanticKITTI and nuScenes validation sets using consistent training settings.

\begin{table}[!htbp]

\caption{Ablation results for different module combinations on the SemanticKITTI and nuScenes validation sets (\%). BL denotes the baseline and TTA denotes test-time augmentation. MAWR and AWC denote the mask-aware wavelet refinement mechanism and the anisotropic wavelet context module, respectively. A check mark indicates that the corresponding configuration is enabled.}\label{tab:4}
\centering
{\small\setlength{\tabcolsep}{4pt}
\begin{tabular*}{\linewidth}{@{\extracolsep{\fill}}lccccccc@{}}
\toprule
BL & MAWR & AWC & TTA & \multicolumn{2}{c}{SemanticKITTI} & \multicolumn{2}{c}{nuScenes} \\
\cmidrule(lr){5-6}\cmidrule(lr){7-8}
 &  &  &  & mIoU & mAcc & mIoU & mAcc \\
\midrule
\(\checkmark\) &  &  &  & 68.7 & 75.3 & 76.5 & 83.8 \\
\(\checkmark\) & \(\checkmark\) &  &  & 69.3 & 76.2 & 77.3 & 84.8 \\
\(\checkmark\) &  & \(\checkmark\) &  & 69.7 & 75.6 & 77.7 & 85.1 \\
\(\checkmark\) & \(\checkmark\) & \(\checkmark\) &  & 70.4 & 76.8 & 78.3 & 85.4 \\
\(\checkmark\) & \(\checkmark\) & \(\checkmark\) & \(\checkmark\) & 71.2 & 77.0 & 78.7 & 85.5 \\
\bottomrule
\end{tabular*}}
\end{table}

As shown in Table~\ref{tab:4}, after introducing MAWR, the model regulates low-frequency structural supplementation and high-frequency detail suppression according to local observation support. The mIoU improves over the baseline by 0.6 and 0.8 percentage points on SemanticKITTI and nuScenes, respectively, demonstrating the effectiveness of local feature refinement under occupancy constraints. When AWC is enabled alone, independent directional decomposition depths and context aggregation adapted to the scanning topology improve the mIoU on the two datasets by 1.0 and 1.2 percentage points, respectively, indicating that direction-dependent multiscale information can improve the semantic representation of range features. Enabling AWC in addition to MAWR further increases the mIoU by 1.1 and 1.0 percentage points, reaching 70.4\% and 78.3\%, respectively. This shows that combining local observation constraints with multiscale directional context can further improve overall segmentation performance. In addition, applying test-time augmentation during inference further improves the mIoU on the two datasets by 0.8 and 0.4 percentage points, respectively.

\begin{table}[!htbp]

\caption{Segmentation performance of different module configurations across distance intervals on the SemanticKITTI validation set (mIoU, \%). Distance is the horizontal distance from each point to the sensor. MAWR-only and AWC-only indicate that only the corresponding module is enabled. Delta mIoU denotes the change in RVWNet mIoU relative to the baseline.}\label{tab:5}
\centering
{\small\setlength{\tabcolsep}{2pt}
\begin{tabular*}{\linewidth}{@{\extracolsep{\fill}}lccccc@{}}
\toprule
Distance interval & baseline & MAWR-only & AWC-only & RVWNet (ours) & \(\Delta\mathrm{mIoU}\) \\
\midrule
\relax [0,20)m & 69.9 & 70.7 & 71.0 & 71.7 & +1.8 \\
\relax [20,25)m & 63.7 & 62.6 & 62.8 & 63.7 & 0.0 \\
\relax [25,30)m & 58.9 & 58.4 & 59.5 & 59.4 & +0.5 \\
\relax [30,40)m & 52.9 & 51.3 & 53.3 & 53.1 & +0.2 \\
\relax [40,50)m & 46.1 & 43.5 & 46.4 & 46.2 & +0.1 \\
\bottomrule
\end{tabular*}}
\end{table}

To further evaluate the effectiveness of the model at different observation distances, we conduct a distance-wise evaluation on the SemanticKITTI validation set, as shown in Table~\ref{tab:5}. In the [0, 20) m interval, relatively dense point clouds provide sufficient observational support for local feature refinement, and introducing MAWR alone improves mIoU by 0.8 percentage points over the baseline. As the observation distance increases, point clouds become progressively sparser, reducing the availability of local observations and limiting the performance gains of MAWR. In contrast, AWC aggregates multiscale contextual information along different directions, providing richer semantic information when local observations are insufficient. Consequently, AWC achieves higher mIoU than the baseline in the [25, 30) m, [30, 40) m, and [40, 50) m intervals. With both modules enabled, RVWNet achieves an mIoU of 71.7\% in the [0, 20) m interval, outperforming the baseline by 1.8 percentage points, while matching or slightly exceeding the baseline across all intervals from 20 to 50 m. These results indicate that local feature refinement by MAWR at short ranges complements contextual modeling by AWC at medium and long ranges, enabling the model to enhance short-range segmentation while maintaining competitive performance at medium and long ranges, thereby improving overall segmentation accuracy.

\begin{table}[!htbp]

\caption{Ablation of occupancy constraints at different projection occupancies on the SemanticKITTI validation set (\%). \(\mathbf{r}_{\mathbf{\text{occ}}}\) is the fraction of valid cells after projecting each point cloud frame onto a 64 by 1024 range grid. The all-ones mask sets the occupancy mask to 1, while the actual occupancy mask uses the observed projection states. Small-object mIoU is the average IoU over bicycle, motorcycle, person, bicyclist, pole, and traffic-sign. Overall denotes results aggregated over all 4071 frames.}\label{tab:6}
\centering
{\footnotesize\setlength{\tabcolsep}{1.5pt}
\begin{tabular*}{\linewidth}{@{\extracolsep{\fill}}lccccccc@{}}
\toprule
\(r_{\text{occ}}\) & Frames & \multicolumn{2}{c}{baseline} & \multicolumn{2}{c}{\shortstack{RVWNet\\(all-ones mask)}} & \multicolumn{2}{c}{\shortstack{RVWNet\\(actual occupancy mask)}} \\
\cmidrule(lr){3-4}\cmidrule(lr){5-6}\cmidrule(lr){7-8}
 &  & mIoU & \shortstack{Small-object\\mIoU} & mIoU & \shortstack{Small-object\\mIoU} & mIoU & \shortstack{Small-object\\mIoU} \\
\midrule
0.50--0.75 & 1098 & 65.2 & 67.3 & 66.2 & 68.1 & 68.9 & 70.0 \\
\(\geq\)0.75 & 2973 & 69.3 & 69.6 & 70.4 & 71.7 & 70.6 & 72.5 \\
Overall & 4071 & 68.7 & 69.3 & 69.7 & 71.0 & 70.4 & 71.2 \\
\bottomrule
\end{tabular*}}
\end{table}

To further examine the role of actual observation support in feature updates, Table~\ref{tab:6} compares the segmentation performance of the all-ones mask and the actual occupancy mask under different projection occupancy levels. For the occupancy range \([0.50,0.75)\), the actual occupancy mask achieves an mIoU of 68.9\% and a small-object mIoU of 70.0\%, improving these two metrics over the all-ones mask by 2.7 and 1.9 percentage points, respectively. In the group with an occupancy of at least 0.75, both metrics are still improved. Overall, the actual occupancy mask improves the overall mIoU and small-object mIoU over the all-ones mask by 0.7 and 0.2 percentage points, respectively. These results support incorporating actual observation states into feature updates and show that the benefits are more pronounced in groups with relatively insufficient observation coverage.

\begin{table}[!htbp]

\caption{Ablation results for different directional decomposition-depth configurations in AWC on the SemanticKITTI and nuScenes validation sets (\%). \(\mathbf{b}_{\mathbf{v}}\) and \(\mathbf{b}_{\mathbf{h}}\) denote the baseline vertical and horizontal decomposition depths, respectively, and \(\mathbf{\delta}\) denotes an additional vertical-depth increment. Each group of \(\left( \mathbf{L}_{\mathbf{v}}\mathbf{,}\mathbf{L}_{\mathbf{h}} \right)\) lists the actual decomposition depths of the four feature stages in order.}\label{tab:7}
\centering
{\small\setlength{\tabcolsep}{4pt}
\begin{tabular*}{\linewidth}{@{\extracolsep{\fill}}lccccc@{}}
\toprule
\((b_v,b_h,\delta)\) & Configuration & \multicolumn{2}{c}{SemanticKITTI} & \multicolumn{2}{c}{nuScenes} \\
\cmidrule(lr){3-4}\cmidrule(lr){5-6}
 &  & mIoU  & mAcc  & mIoU  & mAcc  \\
\midrule
(4,5,0) & (4,5)(3,4)(2,3)(1,2) & 69.4 & 75.9 & 77.5 & 85.6 \\
(4,6,0) & (4,6)(3,5)(2,4)(1,3) & 70.1 & 76.2 & 77.4 & 85.0 \\
(5,5,0) & (5,5)(4,4)(3,3)(2,2) & 69.0 & 75.2 & 77.7 & 84.6 \\
(5,6,0) & (5,6)(4,5)(3,4)(2,3) & 69.4 & 76.3 & 77.5 & 84.8 \\
(4,6,1) & (4,6)(3,5)(3,4)(2,3) & 69.7 & 75.7 & 76.9 & 84.6 \\
(5,6,1) & (5,6)(4,5)(4,4)(3,3) & 70.4 & 76.8 & 78.3 & 85.4 \\
\bottomrule
\end{tabular*}}
\end{table}

We further adjust the axial decomposition depths and deep-stage vertical expansion in AWC to examine the effect of different context extents on segmentation performance, as shown in Table~\ref{tab:7}. Starting from the \((5,6,0)\) configuration, adding vertical decomposition to the last two stages improves the mIoU on SemanticKITTI and nuScenes by 1.0 and 0.8 percentage points, respectively, reaching 70.4\% and 78.3\%. This indicates that expanding deep-stage vertical structural information at this baseline depth enhances semantic discrimination. In contrast, applying the same expansion to the \((4,6,0)\) configuration decreases the two mIoU scores by 0.4 and 0.5 percentage points, respectively, showing that the effect of the expansion depends on the compatibility between the baseline depth and the stage scale. Overall, the \((5,6,1)\) configuration achieves the highest mIoU on both datasets. While maintaining horizontal context coverage, this configuration enables deep features to aggregate vertical structural information over a larger range and maintains the best segmentation performance.

\begin{table}[!htbp]

\caption{Effect of input range-image resolution on the segmentation performance of RVWNet on the SemanticKITTI and nuScenes validation sets (\%). Resolution is expressed as \(\mathbf{H \times W}\), where \(\mathbf{H}\) and \(\mathbf{W}\) denote the height and width of the range image, respectively.}\label{tab:8}
\centering
{\small\setlength{\tabcolsep}{4pt}
\begin{tabular*}{\linewidth}{@{\extracolsep{\fill}}lccccc@{}}
\toprule
\multicolumn{3}{c}{SemanticKITTI} & \multicolumn{3}{c}{nuScenes} \\
\cmidrule(lr){1-3}\cmidrule(lr){4-6}
Resolution & mIoU & mAcc & Resolution & mIoU & mAcc \\
\midrule
64\(\times\)480 & 69.2 & 76.1 & 32\(\times\)480 & 78.1 & 85.4 \\
64\(\times\)512 & 69.0 & 75.4 & 32\(\times\)512 & 78.3 & 85.4 \\
64\(\times\)1024 & 70.4 & 76.8 & 32\(\times\)1024 & 75.5 & 83.5 \\
64\(\times\)1920 & 68.6 & 75.3 & 32\(\times\)1920 & 72.0 & 79.9 \\
\bottomrule
\end{tabular*}}
\end{table}

In addition to the extent of context aggregation, the input resolution of range images also affects the representation of range features. We therefore keep the height of the range images fixed and compare segmentation performance at different horizontal resolutions, as shown in Table~\ref{tab:8}. On SemanticKITTI, increasing the width from \(512\) to \(1024\) improves the mIoU by 1.4 percentage points to 70.4\%, indicating that refining the projection grid improves segmentation performance on this dataset. However, further increasing the width to \(1920\) decreases the mIoU by 1.8 percentage points. On nuScenes, the resolution of \(32 \times 512\) achieves the highest mIoU of 78.3\%. Further increasing the width to \(1024\) and \(1920\) decreases the mIoU by 2.8 and 6.3 percentage points, respectively. The two datasets exhibit different resolution requirements, indicating that higher resolution does not necessarily lead to improved performance. Therefore, we use \(64 \times 1024\) and \(32 \times 512\) as the input resolutions for SemanticKITTI and nuScenes, respectively, achieving the best mIoU among the compared settings.

\clearpage
\subsection{Limitations}\label{sec:p131}

\begin{figure}[!htbp]
\centering
\includegraphics[width=\linewidth]{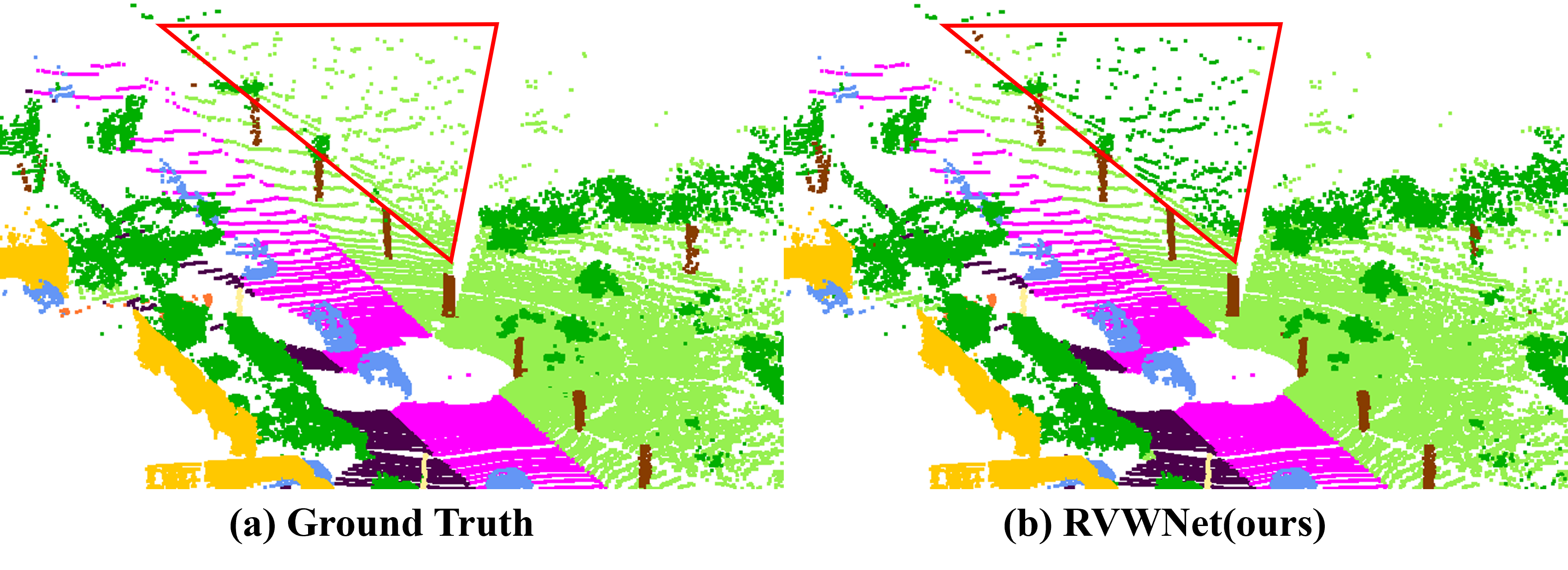}
\caption{A failure case of RVWNet in a sparse terrain region. The left panel shows ground truth and the right panel shows predictions. Some terrain within the red boxes is misclassified as vegetation.}\label{fig:9}
\end{figure}

Although RVWNet achieves relatively good segmentation results in various road scenes, class confusion still occurs in large sparse regions. As shown in Fig.~\ref{fig:9}, some continuously undulating terrain within the red boxes is misclassified as vegetation. This case indicates that when a continuous structure is represented by only a small number of discrete echoes, existing frameworks still have difficulty recovering missing geometric information from limited observations, and thus are prone to confusing terrain with low vegetation. RVWNet refines existing features through observation constraints and aggregates contextual information, but its representation remains limited by the geometric information in the input. In the future, structure completion and detail recovery under sparse observations can be further investigated to improve the discrimination of geometrically similar classes.

\FloatBarrier
\section{Conclusion}\label{sec:p135}

In this study, we introduce RVWNet, an occupancy-aware wavelet network for LiDAR range-view semantic segmentation. To address the uneven observation coverage and structural differences along scanning directions in range images, RVWNet uses occupancy information to constrain feature updates and organizes multiscale context according to the scanning topology, thereby improving feature representation and spatial structure modeling under sparse observations. Experiments on SemanticKITTI and nuScenes validate the effectiveness of RVWNet, demonstrating improved segmentation accuracy while maintaining good inference efficiency. The failure cases show that the model still exhibits class confusion when geometric structures are missing in large sparse regions. Future work can further investigate structure completion under sparse observations to improve the segmentation of geometrically similar classes.

\FloatBarrier
\begin{backmatter}
\bmsection{CRediT authorship contribution statement}
\textbf{\href{mailto:3250608055@stu.cuit.edu.cn}{\textcolor{black}{Guoping Wang}}:} Conceptualization, Methodology, Software, Investigation, Formal analysis, Visualization, Writing -- original draft.
\textbf{\href{mailto:chenchuang@stu.scu.edu.cn}{\textcolor{black}{Chuang Chen}}:} Methodology, Validation, Formal analysis, Writing -- review \& editing.
\textbf{\href{mailto:3250608034@stu.cuit.edu.cn}{\textcolor{black}{Yang Wang}}:} Validation, Investigation, Data curation, Visualization, Writing -- review \& editing.
\textbf{\href{mailto:yilin@scu.edu.cn}{\textcolor{black}{Yi Lin}}:} Supervision, Resources, Writing -- review \& editing.
\textbf{\href{mailto:gewenyi15@cuit.edu.cn}{\textcolor{black}{Wenyi Ge}}:} Conceptualization, Supervision, Project administration, Funding acquisition, Writing -- review \& editing.

\bmsection{Declaration of competing interest}
The authors declare that they have no known competing
financial interests or personal relationships that
could have appeared to influence the work reported
in this paper.

\bmsection{Data availability}
The SemanticKITTI and nuScenes datasets used in
this study are available from their respective
official websites under their applicable terms
of use.
The source code of RVWNet is available at
\url{https://github.com/cnldkp/RVWNet.git}.

\bmsection{Acknowledgements}
This work was supported by the Sichuan Science and Technology
Program (Grant No. 2026YFRG0016).
\end{backmatter}

\bibliography{refs}
\end{document}